\documentclass[journal]{IEEEtran}

\usepackage{cite}
\usepackage{amsmath,amssymb,amsfonts,bm,mathtools}
\usepackage{amsthm}
\usepackage{graphicx}
\usepackage{booktabs,multirow,array}
\usepackage{xcolor}
\usepackage{url}
\usepackage{float} 
\usepackage{comment}
\usepackage{stfloats}

\newtheorem{proposition}{Proposition}
\begin{document}

\title{Demand-Aware Visual-Token Transmission for Multi-User Wireless-Edge VLM Inference}

\author{Na Yan,
	Yansha Deng,~\IEEEmembership{Senior Member,~IEEE,}
	Robert Schober,~\IEEEmembership{Fellow,~IEEE}%
	\thanks{N. Yan is with the College of Information Science and Engineering, Northeastern University, Shenyang, China. (e-mail: yanna@ise.neu.edu.cn). This work was conducted while Na Yan was with King’s College London.}
	\thanks{Y. Deng is with the Department of Engineering, King's College London, London WC2R 2LS, U.K. (e-mail: yansha.deng@kcl.ac.uk)(Corresponding author: Yansha Deng).}
	\thanks{R. Schober is with the Institute for Digital Communication, Friedrich-Alexander-Universit\"at Erlangen-N\"urnberg, 91052 Erlangen, Germany (e-mail: robert.schober@fau.de).}}

	\vspace{-20pt}
	\maketitle
	
	\begin{abstract}
		
Wireless-edge vision-language model (VLM) inference enables resource-constrained user devices to access computation-intensive multimodal reasoning at edge servers, but transmitting dense visual tokens from multiple devices over a shared uplink creates a communication bottleneck under latency constraints. Existing visual-token reduction methods mainly optimize token selection for individual requests, but they do not address how limited wireless resources should be allocated according to the heterogeneous visual information demands of multiple concurrent VLM requests. To address this gap, we propose a query-conditioned demand-aware visual-token transmission framework for multi-user wireless-edge VLM inference. Our proposed framework uses a training-free query-conditioned visual demand estimator (Q-VDE) to estimate request-level visual-token demand before transmission, calibrates the estimated demand into target-dependent token requirements, allocates uplink bandwidth using Target-QoS-aware Resource Allocation (TQRA), and applies diversity-preserving relevance-guided token selection (DPRG-TS) within each allocated transmission budget. Experimental results show that Q-VDE captures request-level differences in visual-token demand, DPRG-TS reduces the token budget needed to reach a target accuracy, and TQRA substantially increases target-accuracy satisfaction under limited bandwidth. Compared with the best evaluated baseline, TQRA improves target satisfaction by 13 percentage points at 60~MHz and reduces the bandwidth required for 85\% target-accuracy satisfaction by approximately 46\%.
	\end{abstract}

	
	\section{Introduction}
	
	Recent advances in vision-language models (VLMs) have made visual question answering, text-rich image understanding, and multimodal reasoning important capabilities for intelligent edge applications~\cite{liu2023visualinstruction,bai2023qwenvl}. Such capabilities are particularly relevant in mobile and embodied applications, including robotics, augmented reality, and industrial inspection, where edge agents repeatedly capture scene images and request task-specific visual understanding from VLMs, such as reading text, identifying objects, or checking scene details relevant to the ongoing task~\cite{chen2026agenticenergy}.
	However, running complete VLM inference on such devices is often impractical because of their limited computation, memory, and energy budgets. This motivates a wireless-edge deployment in which user devices perform lightweight visual processing and offload computation-intensive VLM reasoning to an edge server~\cite{hsu2026prosemcom,song2025collaborativevlm}, reducing device-side workload and enabling multiple wireless users to share a more capable edge-server VLM.
	
	Despite these advantages, wireless-edge VLM inference shifts part of the system cost from local computation to uplink communication~\cite{hsu2026prosemcom,song2025collaborativevlm}. Each request may require transmitting a large number of high-dimensional visual tokens, and mobile or embodied devices can generate such requests frequently as they continuously interact with the physical environment and rely on VLMs for task-specific reasoning. The large payload and repeated device--edge interaction together introduce substantial communication overhead. Beyond this overhead issue, practical wireless-edge deployments also face constrained-resource and QoS challenges in multi-user scenarios, where users share both the edge VLM service and the wireless network~\cite{zhang2025multimodaltoken,yang2025mgsc}. Under limited uplink spectrum and latency constraints, excessive visual-token transmission can reduce the number of requests served on time and degrade inference quality, making it a system-level bottleneck for scalable edge VLM inference.
	
	The above communication bottleneck motivates visual-token reduction as a key mechanism for efficient wireless-edge VLM inference. Existing visual-token reduction methods have shown that the token cost of VLM inference can be reduced with limited performance degradation by removing redundant or less informative visual tokens~\cite{chen2024fastv,ye2024fitprune,zhang2024sparsevlm,zhang2024vispruner}. However, many of these methods are designed to prune visual tokens during VLM inference, where token importance can be estimated from intermediate attention or hidden states during model execution~\cite{chen2024fastv,ye2024fitprune,zhang2024sparsevlm}. This operating mode is less suitable for wireless-edge VLM inference, where visual tokens should be reduced at the device before uplink transmission and before edge-side VLM reasoning is performed~\cite{hsu2026prosemcom,song2025collaborativevlm,yang2026last}. Moreover, these methods mainly focused on efficient token selection for individual requests, without considering how token budgets should be assigned across users sharing wireless resources.
	Some server-assisted VLM inference studies have explored collaborative processing between user devices and edge servers, where visual information is processed or compressed at the device before server-side VLM reasoning. Representative approaches reduce communication or inference cost through progressive visual transmission, selective retransmission, or query-aware pre-transmission token pruning~\cite{hsu2026prosemcom,song2025collaborativevlm,yang2026last}. These studies mainly considered single-user inference, rather than the system-level problem of supporting multi-access scenarios.
	
	From the communication perspective, semantic and goal-oriented communication provides a foundation for designing communication systems according to downstream task performance rather than bit-level reconstruction~\cite{gunduz2023semanticJSAC,shao2023VLvfe}. Recent multi-user semantic-communication studies further discussed resource management in generative semantic systems~\cite{yang2025mgsc}, while multimodal token-transmission studies optimized bandwidth, power, and token length under wireless constraints~\cite{zhang2025multimodaltoken}. However, these studies usually formulated resource allocation with task-level utility functions or loss models, without explicitly characterizing the request-dependent token requirement of VLM inference. In multi-user wireless VLM inference, the token budget required to meet a target QoS depends on both the visual evidence needed by each request and the wireless cost of delivering the corresponding tokens. Consequently, users with comparable channel conditions may require different token budgets, while requests with similar token requirements may consume different bandwidth under different channel and latency conditions. This coupling motivates demand-aware resource allocation that jointly accounts for request-level visual-token requirements and wireless transmission costs.

	To bridge this gap, we propose a query-conditioned demand-aware visual-token transmission framework for multi-user wireless-edge VLM inference. The objective is to align resource allocation with request-level inference-QoS requirements under heterogeneous visual demands and communication conditions. By incorporating request-level visual-token demand estimation into multi-user scheduling, the proposed framework assigns wireless resources according to the inference requirements of individual requests rather than channel conditions alone. This provides a demand-aware basis for coordinating visual-token transmission under heterogeneous requests, channel conditions, and latency constraints.
	The main contributions of this paper are summarized as follows.
\begin{itemize}
	\item We design a query-conditioned visual demand estimator (Q-VDE) that converts a normalized image--query evidence distribution into a request-level demand score according to how widely query-relevant visual evidence is distributed across visual tokens. Using only information available at the user side before transmission, Q-VDE does not require ground-truth labels or online edge-server inference, providing a lightweight input for demand-aware scheduling.
	
	\item Building on the request-level visual demand obtained from Q-VDE, we develop a Target-QoS-aware Resource Allocation (TQRA) scheme for demand-aware visual-token transmission over a shared uplink. TQRA incorporates calibrated token requirements derived from this demand and converts them into bandwidth costs under heterogeneous channel and latency conditions. By protecting a fraction of the max--min QoS level before optimizing target-accuracy satisfaction, TQRA balances worst-user performance and overall request satisfaction under limited uplink bandwidth.
	
	\item We propose a diversity-preserving relevance-guided token selector (DPRG-TS) to mitigate accuracy loss under allocated token budgets. DPRG-TS augments query-relevance ranking with feature-diversity criterion, reducing redundant selections among visually similar tokens while preserving complementary evidence for VLM reasoning under limited budgets.
\end{itemize}
The rest of this paper is organized as follows. Section II reviews the most relevant literature. Section III presents the system model and problem formulation. Section IV introduces Q-VDE. Section V presents DPRG-TS. Section VI describes the demand-to-budget calibration and the proposed TQRA policy. Section VII reports the experimental results, and Section VIII concludes the paper.
	
	\section{Related Work}\label{sec:related}
	The literature most closely related to this work can be organized into three directions: visual-token reduction for efficient VLM inference, wireless-edge VLM inference, and semantic and token communication for intelligent networks. Table~\ref{tab:related_work} provides a compact capability comparison. In the table, image--query denotes explicit query conditioning, target-driven requirement denotes deriving a token requirement from a target task utility, and RA denotes radio-resource allocation.
	
	\begin{table*}[t]
		\centering
		\caption{Comparison with representative related methods ($\triangle$: partial support).}
		\label{tab:related_work}
		\setlength{\tabcolsep}{5.5pt}
		\renewcommand{\arraystretch}{1.08}
		\begin{tabular}{lcccccc}
			\toprule
			\textbf{Method}
			& \textbf{Query-conditioned}
			& \textbf{Req.-level demand}
			& \textbf{Target-cond. req.}
			& \textbf{Token control}
			& \textbf{Multi-user RA}
			& \textbf{QoS protection} \\
			\midrule
			
			FastV / FitPrune \cite{chen2024fastv,ye2024fitprune}
			& -- & -- & -- & \checkmark & -- & -- \\
			
			SparseVLM / ATP-LLaVA \cite{zhang2024sparsevlm,ye2025atpllava}
			& \checkmark & -- & -- & \checkmark & -- & -- \\
			
			OccamToken \cite{li2026occamtoken}
			& \checkmark & -- & -- & \checkmark & -- & -- \\
			
			LAST \cite{yang2026last}
			& \checkmark & -- & -- & \checkmark & -- & -- \\
			
			ProSemCom \cite{hsu2026prosemcom}
			& -- & -- & -- & $\triangle$ & -- & -- \\
			
			Song and Kim \cite{song2025collaborativevlm}
			& \checkmark & -- & -- & $\triangle$ & -- & -- \\
			
			TokCom \cite{qiao2025tokcom}
			& -- & -- & -- & $\triangle$ & -- & -- \\
			
			Video TokenCom \cite{men2026videotokcom}
			& \checkmark & -- & -- & $\triangle$ & -- & -- \\
			
			M-GSC \cite{yang2025mgsc}
			& -- & -- & -- & -- & $\triangle$ & -- \\
			
			ToDMA \cite{qiao2025todma}
			& -- & -- & -- & $\triangle$ & -- & -- \\
			
			Wireless TokenCom \cite{zeinali2026wirelesstokcom}
			& -- & -- & -- & $\triangle$ & \checkmark & -- \\
			
			FAST \cite{wang2026fast}
			& -- & -- & -- & -- & \checkmark & -- \\
			
			Multimodal token Tx. \cite{zhang2025multimodaltoken}
			& -- & -- & $\triangle$ & \checkmark & \checkmark & -- \\
			
			\textbf{Ours}
			& \checkmark
			& \checkmark
			& \checkmark
			& \checkmark
			& \checkmark
			& \checkmark \\
			
			\bottomrule
			\vspace{-15pt}
		\end{tabular}
	\end{table*}

\subsection{Visual-Token Reduction for VLMs}
Visual-token reduction methods improved VLM inference efficiency by identifying and discarding tokens that contributed little to model predictions. FastV estimated token importance using attention patterns in shallow language-model layers and pruned low-importance visual tokens in subsequent layers~\cite{chen2024fastv}. FitPrune derived a layer-wise pruning schedule by minimizing the divergence between attention distributions before and after pruning under a predefined computational budget~\cite{ye2024fitprune}, whereas SparseVLM employed text-guided attention to retain visual tokens relevant to the input prompt~\cite{zhang2024sparsevlm}.
Subsequent studies further refined token-selection criteria and adaptive budgeting strategies. VisPruner used vision-encoder attention and feature similarity to retain salient tokens while reducing visual redundancy~\cite{zhang2024vispruner}, while DivPrune reduced redundancy by maximizing feature diversity among the retained tokens~\cite{Alvar_2025_CVPR}. ATP-LLaVA determined instance- and layer-specific pruning ratios~\cite{ye2025atpllava}, whereas OccamToken selected image- and query-dependent token budgets through training-free thresholding~\cite{li2026occamtoken}. Collectively, these studies demonstrated that both token relevance and the appropriate retention budget varied across images, queries, and model layers. Nevertheless, they were designed primarily to reduce computation within a stand-alone VLM inference pipeline. Their designs either relied on intermediate model states or assumed local access to both encoded visual tokens and the language-model decoder, while overlooking wireless transmission costs, time-varying channel conditions, and heterogeneous edge-computing resources. Consequently, they did not directly address the central challenge of wireless edge-assisted VLM inference: determining which visual tokens and how many of them, should be transmitted under joint communication and computation constraints.
	
	\vspace{-10pt}
\subsection{Wireless-Edge VLM Inference}
Wireless edge-assisted VLM inference reduced the computational burden on
resource-constrained user devices by transmitting images or intermediate
visual representations to more capable edge servers. ProSemCom compressed
visual tokens into progressively refinable representations, enabling a
flexible tradeoff between transmission cost and the fidelity of server-side
VLM inference under varying network conditions
~\cite{hsu2026prosemcom}. Song and Kim developed a two-stage framework in
which the server first processed a global image and requested a
detail-preserving region only when its output uncertainty exceeded a
predefined threshold~\cite{song2025collaborativevlm}. LAST instead selected
query-relevant visual tokens before transmission by employing a compact
user-side VLM as a guidance proxy for the server-side model
~\cite{yang2026last}.
Although these methods reduced user-to-server traffic through progressive
transmission, feedback-based retransmission, or pre-transmission token
selection, they considered request-level transmission adaptation in
isolation and did not address competition among multiple users for shared
wireless resources. 

\subsection{Semantic and Token Communications}
Semantic and goal-oriented communication studies focuses on preserving information that is relevant to the downstream task, instead of pursuing bit-level reconstruction \cite{gunduz2023semanticJSAC,shao2023VLvfe}. In multi-user settings, this principle has also been incorporated into resource allocation. M-GSC considered semantic representation, task decomposition, and resource management for multi-user generative semantic communication \cite{yang2025mgsc}, while FAST allocated bandwidth according to semantic dependencies, user priorities, and channel condition\cite{wang2026fast}.
With the development of foundation models, recent studies have further considered tokens as communication units. TokCom developed a cross-modal, context-aware token communication framework \cite{qiao2025tokcom}, and Video TokenCom used textual intent to assign unequal coding rates to video tokens and adapted source and channel coding to link conditions \cite{men2026videotokcom}. For multi-user token transmission, ToDMA introduced token-domain multiple access and context-assisted token recovery for massive uncoordinated uplink devices \cite{qiao2025todma}, while Wireless TokenCom jointly optimized tokenizer agreement, subchannel assignment, and beamforming for multi-user video-token delivery \cite{zeinali2026wirelesstokcom}. Multimodal token transmission further considered joint optimization of bandwidth, power, and transmitted token length for multi-user inference \cite{zhang2025multimodaltoken}.

These task-aware resource-allocation approaches typically characterize the relationship between communication resources and inference performance at the task level. Such a task-level abstraction, however, does not capture the potentially large variation in inference demand across individual requests within the same task. This variation is important in multi-user systems, where limited wireless resources must be distributed among concurrent requests: ignoring request-level demand can lead to inefficient resource allocation and reduce the number of requests that meet their QoS targets. Despite recent progress in semantic and token communications, how request-level inference demand should be characterized and incorporated into multi-user wireless resource allocation remains largely unexplored.

	\section{System Model and Problem Formulation}\label{sec:system}
	This section introduces the multi-user wireless-edge VLM inference system and formulates the corresponding resource-allocation problem. We first describe the system architecture and characterize how wireless bandwidth, channel conditions, and latency constraints determine the feasible visual-token budget for each user. We then formulate the joint bandwidth-allocation and token-selection problem under request-specific inference targets.
\vspace{-10pt}
	\subsection{Multi-User Wireless Edge VLM Architecture}
\begin{figure*}[t]
		\centering
		\includegraphics[width=0.96\textwidth]{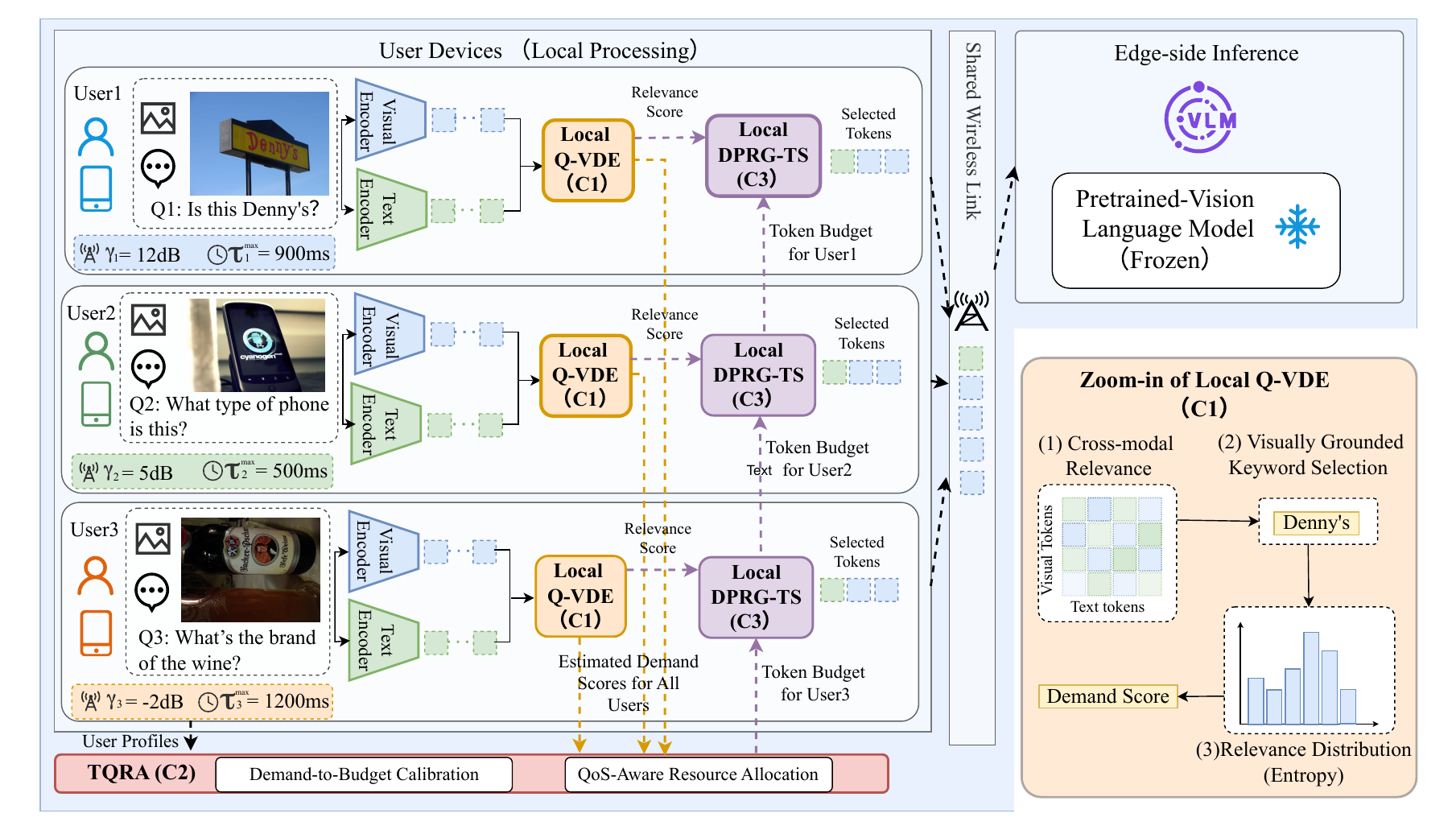}
		\caption{Proposed multi-user wireless-edge VLM inference framework.
			Q-VDE estimates request-level visual demand, TQRA allocates bandwidth
			based on calibrated token requirements, and DPRG-TS selects visual tokens
			within the assigned budgets.}
		\label{fig:systemmodel}
		\vspace{-15pt}
	\end{figure*}

We consider an uplink multi-user wireless-edge VLM inference system with user set  $\mathcal U=\{1,\ldots,U\}$. User $i\in\mathcal U$ submits an inference request consisting of an image $x_i$ and an associated query $q_i$, where the image--query  
pair $(x_i,q_i)$ is referred to as request $i$. The inference result for request  $i$ is required within an end-to-end latency limit $\tau_i^{\max}$. Each user performs local visual processing, while the computation-intensive VLM reasoning is carried out at the edge server. As illustrated in Fig.~\ref{fig:systemmodel}, the users share an uplink of total bandwidth $B$ to access the VLM deployed at an edge server co-located with the base station.
	
A user-side visual encoder encodes image $x_i$ into a set of visual tokens
\begin{equation}
	\mathcal V_i=\{\mathbf v_{i,n}\}_{n=1}^{N_i},
	\label{eq:visual_token_set_system}
\end{equation}
where $N_i$ denotes the number of visual tokens generated from image $x_i$.
A subset $\mathcal S_i\subseteq\mathcal V_i$ is selected for uplink transmission.
The query $q_i$ and the selected visual tokens are transmitted to the edge server
and provided to the deployed VLM for inference.
Each transmitted visual token is represented by $L_{\rm tok}$ bits. The query transmission delay is included in the token-independent latency defined below, while the visual-token transmission delay is modeled explicitly as a function of the transmitted token count.
	\subsection{Wireless Transmission and Token-Budget Model}
	The shared uplink assigns user $i$ a nonnegative orthogonal bandwidth share $b_i$, subject to
	\begin{equation}
		b_i\ge0,\qquad \sum_{i\in\mathcal U}b_i\le B.
		\label{eq:bandwidth_constraint_system}
	\end{equation}
	Let $h_i$ denote the current channel state and $\gamma_i(h_i)$ the corresponding effective received SNR. Under orthogonal allocation and a fixed received-SNR, or equivalently fixed-power-spectral-density, model, the achievable uplink rate is
	\begin{equation}
		R_i(b_i,h_i)=b_i\log_2\!\bigl(1+\gamma_i(h_i)\bigr).
		\label{eq:uplink_rate_system}
	\end{equation}
	
	Let $\tau_i^{\rm fix}$ denote the latency components that are independent of the number of transmitted visual tokens, including local feature extraction, scheduling overhead, query transmission, and token-independent edge-server processing. The time available for visual-token transmission is
	\begin{equation}
		T_i^{\rm tx}=\tau_i^{\max}-\tau_i^{\rm fix},
	\end{equation}
	which is assumed to be positive. If $K_i$ visual tokens are transmitted, the corresponding transmission delay is
	\begin{equation}
		\tau_i^{\rm tx}(K_i,b_i,h_i)
		=\frac{L_{\rm tok}K_i}{R_i(b_i,h_i)}.
		\label{eq:token_transmission_delay}
	\end{equation}
	Accordingly, the end-to-end latency constraint gives the maximum number of visual tokens that can be transmitted as
	\begin{equation}
		K_i^{\max}(b_i,h_i)=
		\min\!\left\{N_i,
		\left\lfloor
		\frac{T_i^{\rm tx}R_i(b_i,h_i)}{L_{\rm tok}}
		\right\rfloor\right\}.
		\label{eq:ki_from_bi}
	\end{equation}
	Thus, the number of visual tokens that can be transmitted depends jointly on the allocated bandwidth, channel state, available transmission time, and per-token payload.

\vspace{-5pt}
\subsection{Joint Bandwidth Allocation and Token Selection Problem}
To ensure the end-to-end latency constraint, the transmitted token subset must satisfy
\begin{equation}
	|\mathcal S_i|\le K_i^{\max}(b_i,h_i).
	\label{eq:token_subset_budget}
\end{equation}
Let $\Psi_i(q_i,x_i,\mathcal S_i)\in[0,1]$ denote the inference utility of request $i$ obtained by the edge-server VLM using the selected visual tokens, and let $A_i^{\rm tar}\in(0,1]$ denote its target utility. The objective is to maximize the number of requests that achieve their target utilities. The resulting joint bandwidth-allocation and token-selection problem is
\begin{subequations}
	\label{eq:original_problem}
	\begin{align}
		\max_{\{b_i,\mathcal S_i\}_{i=1}^{U}}\quad
		&\sum_{i=1}^{U}\mathbf 1\!\left\{
		\Psi_i(q_i,x_i,\mathcal S_i)\ge A_i^{\rm tar}
		\right\} \\
		\mathrm{s.t.}\quad
		&\sum_{i=1}^{U}b_i\le B,\qquad b_i\ge0,
		\quad \forall i,\label{eq:original_problem_bw}\\
		&\mathcal S_i\subseteq\mathcal V_i,
		\quad \forall i,\\
		&|\mathcal S_i|\le K_i^{\max}(b_i,h_i),
		\quad \forall i.
	\end{align}
\end{subequations}

Problem~\eqref{eq:original_problem} cannot be solved directly for three reasons. First, the request-specific utility $\Psi_i(\cdot)$ is unknown before transmission and cannot be evaluated for candidate token subsets without repeated edge-server inference and task-specific supervision. 
Second, token selection is combinatorial, since user $i$ may have up to 
$2^{N_i}$ possible token subsets, making exhaustive search computationally prohibitive as $N_i$ grows. Third, the shared-bandwidth constraint couples the feasible token budgets across users, since each user's token budget depends on its allocated bandwidth as well as its channel and latency conditions.

To address the above challenges, the proposed framework is developed in three stages. 
Section~\ref{sec:demand} first introduces the request-level visual demand estimator. 
Section~\ref{sec:selection} then develops the token-selection method, which is used 
offline to establish the accuracy--budget relationship required for the demand-to-budget 
calibration in Section~\ref{sec:scheduling}. Based on this calibration, 
Section~\ref{sec:scheduling} determines the token requirement and performs multi-user 
bandwidth allocation under heterogeneous channel and latency conditions. During actual 
inference, demand estimation is performed first, followed by bandwidth allocation and 
token selection under the resulting budget.

\section{Query-Conditioned Visual Demand Estimation}\label{sec:demand}
To characterize the heterogeneous visual-information demands of each request before transmission, we develop Q-VDE using only information available at the user side, without requiring task labels or edge-server inference. Q-VDE characterizes visual demand according to the spatial extent of query-relevant visual evidence: requests supported by localized evidence are expected to require fewer visual tokens, whereas requests whose relevant evidence is distributed over broader image regions are expected to require more. Accordingly, Q-VDE first identifies the query content most relevant to the image, and constructs a query-conditioned visual evidence distribution, and quantifies its dispersion to obtain a scalar demand indicator $d_i$. A larger $d_i$ indicates that query-relevant visual evidence is distributed over a broader set of visual tokens and hence a higher relative visual demand. The score $d_i$ is used in Section~\ref{sec:scheduling} to derive a target-dependent token requirement for resource allocation.
\subsection{Visually Grounded Query Representation}
Let $\mathcal T_i=\{\mathbf t_{i,\ell}\}_{\ell=1}^{L_i^{\rm q}}$ denote the
embeddings of the $L_i^{\rm q}$ query tokens in a common embedding space with
the visual-token representations in $\mathcal V_i$. The cosine similarity
between query token $\ell$ and visual token $n$ is
\begin{equation}
	\xi_{i,n,\ell}
	=
	\frac{\mathbf v_{i,n}^{\mathsf T}\mathbf t_{i,\ell}}
	{\|\mathbf v_{i,n}\|_2\|\mathbf t_{i,\ell}\|_2}.
	\label{eq:token_visual_similarity}
\end{equation}

For each visual token, a softmax over the query-token dimension gives its
relative association with the query tokens:
\begin{equation}
	m_{i,n,\ell}
	=
	\frac{\exp(\xi_{i,n,\ell})}
	{\sum_{\ell'=1}^{L_i^{\rm q}}\exp(\xi_{i,n,\ell'})}.
	\label{eq:token_visual_normalization}
\end{equation}

Let $\mathbf p_i^{\rm cls}=\{p_{i,n}^{\rm cls}\}_{n=1}^{N_i}$ denote the
normalized global visual prior obtained from the CLS-to-token attention of
the user-side visual encoder. The attention weights are averaged over
attention heads and normalized over the $N_i$ visual tokens.

The visually grounded importance of query token $\ell$ is defined as
\begin{equation}
	s_{i,\ell}
	=
	\sum_{n=1}^{N_i}p_{i,n}^{\rm cls}m_{i,n,\ell}.
	\label{eq:query_token_importance}
\end{equation}
A larger $s_{i,\ell}$ indicates a stronger association between the query token
and globally important visual content. Since
$\sum_{\ell=1}^{L_i^{\rm q}}s_{i,\ell}=1$, the scores
$\{s_{i,\ell}\}_{\ell=1}^{L_i^{\rm q}}$ form a normalized importance
distribution over the query.

Let $\ell_{i,j}^{*}$ denote the index of the query token associated with the
$j$-th largest importance score, such that
\[
s_{i,\ell_{i,1}^{*}}
\ge
\cdots
\ge
s_{i,\ell_{i,L_i^{\rm q}}^{*}}.
\]
Q-VDE retains the smallest number of query tokens whose cumulative importance
reaches a threshold $\eta$:
\begin{equation}
	M_i
	=
	\min\left\{
	m:
	\sum_{j=1}^{m}s_{i,\ell_{i,j}^{*}}
	\ge
	\eta
	\right\},
	\qquad
	\eta\in(0,1].
	\label{eq:query_token_top_p}
\end{equation}
The corresponding retained index set is
\begin{equation}
	\mathcal I_i^{*}
	=
	\{\ell_{i,1}^{*},\ldots,\ell_{i,M_i}^{*}\}.
	\label{eq:retained_query_tokens}
\end{equation}
This cumulative-mass criterion adaptively retains the most visually grounded
query content for each request.
\subsection{Query-Conditioned Evidence Construction}
Let $\mathcal I_i^{*}
=\{\ell_{i,1}^{*},\ldots,\ell_{i,M_i}^{*}\}$
denote the indices of the retained query tokens. For each retained query token,
we normalize its similarity scores over the visual tokens to obtain
\begin{equation}
	\bar a_{i,m,n}
	=
	\frac{\exp\!\left(\xi_{i,n,\ell_{i,m}^{*}}\right)}
	{\sum_{n'=1}^{N_i}
		\exp\!\left(\xi_{i,n',\ell_{i,m}^{*}}\right)},
	\qquad
	m=1,\ldots,M_i .
	\label{eq:assoc}
\end{equation}
Thus,
$\bar{\mathbf A}_i=[\bar a_{i,m,n}]
\in\mathbb R^{M_i\times N_i}$
contains the query-conditioned visual evidence distributions, where each row
describes how the visual evidence associated with one retained query token is
distributed over the visual tokens.

A direct average of these evidence distributions may overemphasize visual tokens that receive high evidence from multiple retained query tokens. We therefore quantify the overlap between the evidence distributions of two retained query tokens as
\begin{equation}
	o_{i,m,m'}
	=
	\sum_{n=1}^{N_i}
	\min\!\left(\bar a_{i,m,n},\bar a_{i,m',n}\right),
	\qquad m\ne m',
	\label{eq:query_token_overlap}
\end{equation}
and define the average evidence overlap of retained query token $m$ as
\begin{equation}
	\bar o_{i,m}
	=
	\frac{1}{M_i-1}
	\sum_{\substack{m'=1\\m'\ne m}}^{M_i}
	o_{i,m,m'},
	\qquad M_i>1.
	\label{eq:query_token_avg_overlap}
\end{equation}
Retained query tokens with less overlapping visual evidence are assigned larger
normalized uniqueness weights:
\begin{equation}
	\tilde\nu_{i,m}
	=
	\begin{cases}
		\displaystyle
		\frac{1-\bar o_{i,m}}
		{\sum_{j=1}^{M_i}(1-\bar o_{i,j})},
		& \sum_{j=1}^{M_i}(1-\bar o_{i,j})>0,\\[3mm]
		\displaystyle\frac{1}{M_i},
		& \text{otherwise}.
	\end{cases}
	\label{eq:query_token_weight}
\end{equation} The query-conditioned visual
evidence distribution is then obtained as
\begin{equation}
	\tilde c_{i,n}
	=
	\sum_{m=1}^{M_i}\tilde\nu_{i,m}\bar a_{i,m,n},
	\qquad
	\sum_{n=1}^{N_i}\tilde c_{i,n}=1.
\label{eq:query_evidence_normalization}
\end{equation}
	
The query-conditioned evidence may underrepresent visually important content
that is only weakly associated with the retained query tokens. We therefore fuse it with the global visual prior $\mathbf p_i^{\rm cls}$ introduced above:
\begin{align}
	f_{i,n}
	&=
	\max\!\left(\tilde c_{i,n},p_{i,n}^{\rm cls}\right),
	\label{eq:evidence_fusion}\\
	e_{i,n}
	&=
	\frac{f_{i,n}}
	{\sum_{n'=1}^{N_i}f_{i,n'}}.
	\label{eq:fused_evidence_distribution}
\end{align}
The max fusion preserves visual tokens that are strongly supported by either
the query-conditioned evidence or the global visual prior. The resulting
vector $\mathbf e_i=\{e_{i,n}\}_{n=1}^{N_i}$ is the final visual evidence
distribution used to quantify the visual demand of request $i$.

\subsection{Entropy-Based Visual Demand Quantification}
We interpret a concentrated evidence distribution as suggesting a more localized pattern of query-relevant visual information, and a diffuse distribution as
suggesting that such information is spread over a larger portion of the visual tokens. We quantify this dispersion using the Shannon entropy
\begin{equation}
	H_i
	=
	-\sum_{n=1}^{N_i}e_{i,n}\log e_{i,n}.
	\label{eq:evidence_entropy}
\end{equation}

Exponentiating the entropy maps the evidence dispersion to an effective
token-count scale. In particular, if the evidence is uniformly distributed
over $m$ visual tokens, then $\exp(H_i)=m$. We therefore define
\begin{equation}
	N_i^{\rm eff}=\exp(H_i),
	\qquad
	d_i=\frac{N_i^{\rm eff}}{N_i},
	\label{eq:qvde_score}
\end{equation}
where $d_i$ represents the relative spread of query-relevant visual evidence
over the available visual tokens. In general,
$1\le N_i^{\rm eff}\le N_i$ and $1/N_i\le d_i\le1$.
A larger $d_i$ indicates that the estimated query-relevant evidence is
distributed over a larger fraction of the visual tokens and is used as an indicator of higher relative visual demand.

Q-VDE uses only representations available from the frozen user-side
components and deterministic operations, so $d_i$ can be obtained before bandwidth allocation without requiring any intermediate
outputs from the edge-side VLM. The
query-conditioned evidence $\tilde{\mathbf c}_i$ is reused by the token
selector in Section~\ref{sec:selection}, while $d_i$ is used in
Section~\ref{sec:scheduling} to derive a target-dependent token requirement.
The effective token count $N_i^{\rm eff}=d_iN_i$ characterizes evidence
dispersion and is not treated as a transmission budget.
			\vspace{-10pt}
	
	\section{Diversity-Preserving Relevance-Guided Token Selection}\label{sec:selection}
Given a transmission budget, selecting only the most query-relevant visual tokens may retain redundant information when highly ranked tokens carry overlapping visual evidence. DPRG-TS therefore balances query relevance with visual diversity, aiming to preserve informative and complementary visual evidence within the available token budget.
			\vspace{-10pt}
\subsection{Entropy-Adaptive Token Relevance}
\label{sec:token_selection}

The query-conditioned evidence $\tilde{\mathbf c}_i$ in
\eqref{eq:query_evidence_normalization} captures the relevance of individual visual tokens to the query. However, when this evidence is nearly uniform, it provides little discrimination among the visual tokens. DPRG-TS therefore adaptively balances the query-conditioned evidence with the global CLS prior
$\mathbf p_i^{\rm cls}$.

We use the concentration of $\tilde{\mathbf c}_i$ as an indicator of how
strongly it distinguishes among visual tokens. Specifically, its normalized entropy and the corresponding concentration score are
\begin{equation}
	h_i^{\rm q}
	=
	\frac{-\sum_{n=1}^{N_i}\tilde c_{i,n}
		\log \tilde c_{i,n}}{\log N_i},
	\qquad
	\chi_i=1-h_i^{\rm q}.
	\label{eq:query_evidence_concentration}
\end{equation}
The normalization by $\log N_i$ gives $h_i^{\rm q}\in[0,1]$ and hence
$\chi_i\in[0,1]$. A larger $\chi_i$ corresponds to more concentrated
query-conditioned evidence, whereas $\chi_i$ approaches zero as the evidence becomes uniform. For the degenerate case $N_i=1$, we set $h_i^{\rm q}=0$.
	
For a token-wise vector $\mathbf z_i$, let
$z_i^{\min}=\min_n z_{i,n}$ and $z_i^{\max}=\max_n z_{i,n}$.
We define the min--max normalization
\begin{equation}
	\mathcal M_i(z_{i,n})
	=
	\begin{cases}
		\displaystyle
		\frac{z_{i,n}-z_i^{\min}}
		{z_i^{\max}-z_i^{\min}},
		& z_i^{\max}>z_i^{\min},\\[2ex]
		0, & \text{otherwise}.
	\end{cases}
	\label{eq:minmax_relevance}
\end{equation}
This normalization places the CLS prior and query-conditioned evidence on a common scale before fusion. Their entropy-adaptive combination is
\begin{equation}
	\check r_{i,n}
	=
	(1-\chi_i)\mathcal M_i(p_{i,n}^{\rm cls})
	+\chi_i\mathcal M_i(\tilde c_{i,n}).
	\label{eq:entropy_adaptive_relevance}
\end{equation}
Hence, concentrated query-conditioned evidence receives greater weight,
whereas nearly uniform evidence shifts the relevance score toward the
global CLS prior.

Before diversity-aware selection, we further normalize the fused relevance scores so that their dynamic range is comparable with that of the redundancy
term:
\begin{equation}
	r_{i,n}
	=
	\begin{cases}
		\mathcal M_i(\check r_{i,n}),
		& \check r_i^{\max}>\check r_i^{\min},\\
		1, & \text{otherwise}.
	\end{cases}
	\label{eq:normalized_relevance}
\end{equation}
When all fused relevance scores are identical, all visual tokens are treated as equally relevant and the subsequent selection is determined by diversity.

\subsection{Diversity-Preserving Relevance-Guided Selection}

Using the relevance scores $r_{i,n}$ obtained above, DPRG-TS selects $K_i$
visual tokens while reducing redundancy among the selected tokens. Let
$\mathcal C_i=\{1,\ldots,N_i\}$ denote the candidate token indices. If
$K_i=0$, we set $\mathcal S_i=\emptyset$; below, we consider $K_i\ge1$.
To measure the redundancy between visual tokens, we map their cosine
similarity to $[0,1]$:
\begin{equation}
	\sigma_{i,n,j}
	=
	\frac{1}{2}
	\left(
	1+
	\frac{
		\mathbf v_{i,n}^{\mathsf T}\mathbf v_{i,j}
	}{
		\|\mathbf v_{i,n}\|_2
		\|\mathbf v_{i,j}\|_2
	}
	\right),
	\label{eq:token_pair_redundancy_similarity}
\end{equation}
where $\sigma_{i,n,j}\in[0,1]$. Selection is initialized with the most
relevant token:
\begin{equation}
	n_i^{(1)}
	=
	\arg\max_{n\in\mathcal C_i}r_{i,n},
	\qquad
	\mathcal J_i^{(1)}=\{n_i^{(1)}\}.
\end{equation}

At iteration $t$, the redundancy of an unselected token is measured by its largest similarity to the tokens already selected:
\begin{equation}
	\operatorname{Red}_i
	\!\left(n\mid\mathcal J_i^{(t-1)}\right)
	=
	\max_{j\in\mathcal J_i^{(t-1)}}\sigma_{i,n,j}.
	\label{eq:token_redundancy}
\end{equation}
This penalizes candidates that are redundant with the selected set, and the next token is chosen as
\begin{equation}
	\begin{aligned}
		n_i^{(t)}
		={}&
		\arg\max_{n\in\mathcal C_i\setminus\mathcal J_i^{(t-1)}}
		\Bigl\{
		\lambda r_{i,n}\\[-1mm]
		&\hspace{11mm}
		-(1-\lambda)
		\operatorname{Red}_i
		\!\left(n\mid\mathcal J_i^{(t-1)}\right)
		\Bigr\},
	\end{aligned}
	\label{eq:relevance_diversity_selection}
\end{equation}
and the selected index set is updated as
\begin{equation}
	\mathcal J_i^{(t)}
	=
	\mathcal J_i^{(t-1)}\cup\{n_i^{(t)}\},
\end{equation}
until $|\mathcal J_i^{(t)}|=K_i$. The resulting visual-token subset is
\begin{equation}
	\mathcal S_i
	=
	\{\mathbf v_{i,n}:n\in\mathcal J_i^{(K_i)}\},
\end{equation}
with the selected tokens retaining their original token order.

The coefficient $\lambda\in[0,1]$ controls the relevance--diversity tradeoff.
A larger $\lambda$ emphasizes query-conditioned relevance, whereas a smaller
$\lambda$ more strongly penalizes redundancy with previously selected tokens.

DPRG-TS requires neither model retraining nor inference-time feedback from the edge-side VLM. Its computational complexity is dominated by the
$O(N_i^2)$ pairwise similarity computation and the $O(K_iN_i)$ greedy
selection.
	
\section{Target-QoS-aware Resource Allocation}
\label{sec:scheduling}
TQRA converts the request-level visual demand estimated by Q-VDE into
wireless resource requirements and coordinates bandwidth allocation among
multiple concurrent requests. It first derives a target-dependent token
requirement through demand-to-budget calibration, and then translates this
requirement into a bandwidth cost according to the channel and latency
conditions of each user. Based on these request-specific costs, TQRA allocates
the shared uplink bandwidth by balancing minimum QoS protection with the
number of requests that can reach their target utility.
		
\subsection{Demand-to-Budget Calibration}

The Q-VDE score $d_i$ characterizes relative visual demand but does not
directly specify how many visual tokens are required to attain a given target
utility. TQRA therefore calibrates the relationship between visual demand,
token retention, and inference utility using an offline calibration set.

Let $g_i=\phi(d_i)\in\mathcal G$ denote the demand group of request $i$, where
$\phi(\cdot)$ and the corresponding group boundaries are determined from the
offline calibration set and fixed thereafter. Let
$\zeta\in[0,\zeta^{\max}]$ denote the visual-token retention ratio and
\begin{equation}
	\mathcal Z=\{\zeta_0,\ldots,\zeta_J\},
	\qquad
	0\le\zeta_0<\cdots<\zeta_J=\zeta^{\max}\le1,
\end{equation}
denote the calibration ratios. For a retention ratio $\zeta$, define
\begin{equation}
	K_i(\zeta)=\left\lceil \zeta N_i \right\rceil,
\end{equation}
and let $\mathcal S_i(\zeta)$ denote the subset produced by DPRG-TS under this
token budget. The expected utility for demand group $g$ is
\begin{equation}
	A_g(\zeta)
	=
	\mathbb E\!\left[
	\Psi_i(q_i,x_i,\mathcal S_i(\zeta))
	\mid g_i=g
	\right].
	\label{eq:group_expected_utility}
\end{equation}
This group-conditioned relationship characterizes how inference utility varies
with token retention across different levels of visual demand, without
requiring a request-specific utility--budget relationship at inference time.

For each $\zeta_j\in\mathcal Z$, let
$\widehat A_g(\zeta_j)$ denote the empirical estimate of $A_g(\zeta_j)$
over the $n_g$ calibration requests in group $g$, and let
$\widehat s_g(\zeta_j)$ denote the corresponding sample standard deviation.
To account for finite-sample uncertainty and obtain a monotone calibration
relation suitable for deriving token requirements, we define
\begin{equation}
	\underline A_g(\zeta_j)
	=
	\max_{\ell\le j}
	\left[
	\widehat A_g(\zeta_\ell)
	-
	z_{1-\delta_{\rm sem}}
	\frac{\widehat s_g(\zeta_\ell)}{\sqrt{n_g}}
	\right]_{0}^{1},
	\label{eq:calibrated_utility_curve}
\end{equation}
where $[x]_0^1=\min\{1,\max\{0,x\}\}$,
$\delta_{\rm sem}\in(0,1)$ controls the one-sided uncertainty margin, and
$z_{1-\delta_{\rm sem}}$ is the corresponding standard-normal quantile.
The uncertainty margin reduces sensitivity to finite calibration samples,
while the monotone envelope removes local downward fluctuations before the
curve is inverted to determine a token requirement. Monotone linear
interpolation between the calibration points yields the group-level
utility--budget curve $\underline A_g(\zeta)$.

For a target utility $a$ within the calibrated range,
$a\le\underline A_g(\zeta^{\max})$, define the minimum required retention
ratio as
\begin{equation}
	\kappa_g(a)
	=
	\inf\left\{
	\zeta\in[0,\zeta^{\max}]
	:
	\underline A_g(\zeta)\ge a
	\right\}.
	\label{eq:inverse_utility_budget}
\end{equation}
For request $i$ with an attainable target, the corresponding retention ratio
and token requirement are
\begin{equation}
	\zeta_i^{\rm tar}
	=
	\kappa_{g_i}(A_i^{\rm tar}),
	\qquad
	K_i^{\rm tar}
	=
	\left\lceil N_i\zeta_i^{\rm tar}\right\rceil.
\end{equation}
If $A_i^{\rm tar}>
\underline A_{g_i}(\zeta^{\max})$, the target is regarded as unattainable
within the calibrated retention range and is not extrapolated beyond it.
		\vspace{-10pt}	
\subsection{Communication Cost Under Channel Uncertainty}

Recall that $T_i^{\rm tx}=\tau_i^{\max}-\tau_i^{\rm fix}$. To account for
channel uncertainty, let $\underline\gamma_i$ denote a conservative lower
bound on the received SNR satisfying
\begin{equation}
	\Pr\!\left(\gamma_i\ge\underline\gamma_i\right)
	\ge 1-\delta_{{\rm ch},i},
\end{equation}
where $\delta_{{\rm ch},i}\in(0,1)$ is the tolerated channel-outage
probability. The corresponding conservative spectral efficiency is
\begin{equation}
	\underline L_i^{\rm se}
	=
	\log_2(1+\underline\gamma_i).
\end{equation}
With perfect instantaneous CSI, $\underline\gamma_i=\gamma_i$.

For an allocated bandwidth $b_i$, the corresponding continuous relaxation of
the deliverable retention ratio is
\begin{equation}
	\bar\zeta_i(b_i)
	=
	\min\!\left\{
	\zeta^{\max},
	\frac{
		b_iT_i^{\rm tx}\underline L_i^{\rm se}
	}{
		N_iL_{\rm tok}
	}
	\right\}.
	\label{eq:retention_from_bandwidth}
\end{equation}
This relation converts the available communication resources into the
visual-token retention level used by the calibrated utility--budget curve.

For a normalized target-fulfillment level $\rho\in[0,1]$, the bandwidth
required to support utility level $\rho A_i^{\rm tar}$ is
\begin{equation}
	b_i^{\rm req}(\rho)
	=
	\frac{
		N_iL_{\rm tok}\,
		\kappa_{g_i}(\rho A_i^{\rm tar})
	}{
		T_i^{\rm tx}\underline L_i^{\rm se}
	},
	\label{eq:min_bandwidth_requirement}
\end{equation}
provided that
$\rho A_i^{\rm tar}\le
\underline A_{g_i}(\zeta^{\max})$; otherwise,
$b_i^{\rm req}(\rho)=+\infty$.
In particular, $b_i^{\rm req}(1)$ is the relaxed bandwidth requirement for meeting the target utility. The actual transmitted token count remains integer, while the continuous relaxation is used for resource allocation. Equation~\eqref{eq:min_bandwidth_requirement} therefore links the calibrated visual demand and target utility with the user's channel condition and
available transmission time.
	
\subsection{QoS-Constrained Resource Allocation}

We define the normalized target-fulfillment level of request $i$ under the
calibrated group curve as
\begin{equation}
	\rho_i(b_i)
	=
	\min\!\left\{
	1,
	\frac{\underline A_{g_i}(\bar\zeta_i(b_i))}
	{A_i^{\rm tar}}
	\right\}.
	\label{eq:qos_fulfillment}
\end{equation}
Thus, $\rho_i(b_i)=1$ indicates that the calibrated target utility is reached,
while $\rho_i(b_i)<1$ measures the attained fraction of that target.

Pure max--min allocation protects the lowest fulfillment level but may devote
substantial bandwidth to high-cost requests, leaving fewer requests able to
reach their targets. In contrast, pure target admission maximizes the number
of requests reaching their targets but may provide little protection to
requests that cannot be fully served. TQRA introduces a tunable QoS floor to
balance these two objectives.

The max--min reference level is
\begin{equation}
	\rho^{\rm mm}
	=
	\max\left\{
	\rho\in[0,1]:
	\sum_{i=1}^{U}b_i^{\rm req}(\rho)\le B
	\right\},
	\label{eq:maxmin_fulfillment_solution}
\end{equation}
which can be obtained by one-dimensional bisection because
$b_i^{\rm req}(\rho)$ is nondecreasing in $\rho$.
Given $\beta\in[0,1]$, TQRA sets the common QoS floor as
\begin{equation}
	\rho^{\rm floor}=\beta\rho^{\rm mm}.
\end{equation}

After reserving the bandwidth required to maintain this floor, the remaining
bandwidth is used to maximize the number of requests reaching their target
utilities. Let
\begin{equation}
	\mathcal U^{\rm att}
	=
	\left\{
	i\in\mathcal U:
	A_i^{\rm tar}
	\le
	\underline A_{g_i}(\zeta^{\max})
	\right\}
\end{equation}
denote the set of requests whose targets are attainable within the calibrated
retention range. For each $i\in\mathcal U^{\rm att}$, let
$y_i\in\{0,1\}$ indicate whether request $i$ is allocated sufficient bandwidth
to reach its target. The resulting allocation problem is
\begin{subequations}
	\label{eq:qos_bandwidth_alloc}
	\begin{align}
		\max_{\{b_i,y_i\}}\quad
		& \sum_{i\in\mathcal U^{\rm att}}y_i,\\
		\mathrm{s.t.}\quad
		& b_i\ge b_i^{\rm req}(\rho^{\rm floor}),
		\quad \forall i\in\mathcal U,\\
		& b_i\ge y_i b_i^{\rm req}(1),
		\quad \forall i\in\mathcal U^{\rm att},\\
		& \sum_{i=1}^{U}b_i\le B,\quad
		b_i\ge0,\quad
		y_i\in\{0,1\}.
	\end{align}
\end{subequations}

Because all target-attainable requests have equal admission value, an optimal
solution first allocates the QoS-floor bandwidth and then ranks requests in
$\mathcal U^{\rm att}$ by their incremental target-reaching cost
\begin{equation}
	\Delta b_i
	=
	b_i^{\rm req}(1)
	-
	b_i^{\rm req}(\rho^{\rm floor}).
\end{equation}
Requests are promoted to their target levels in ascending order of
$\Delta b_i$ until the remaining bandwidth is insufficient to admit another
request. Any residual bandwidth is then used as a secondary allocation to
further improve the fulfillment levels of requests below their targets through
max--min filling.

The parameter $\beta\in[0,1]$ controls the tradeoff between common QoS
protection and target admission. Increasing $\beta$ raises the common
fulfillment floor toward the max--min reference level, thereby providing
stronger protection to requests with low fulfillment levels. Decreasing
$\beta$ lowers this floor and leaves more bandwidth available for bringing
additional requests to their target utilities. Hence, an intermediate value
of $\beta$ can be selected according to the desired tradeoff between
lower-tail QoS and overall target satisfaction.

\begin{proposition}
	Under the calibrated continuous model, TQRA ensures
	$\rho_i(b_i)\ge\beta\rho^{\rm mm}$ for every request and maximizes the
	number of target-attainable requests reaching their calibrated target
	utilities among all bandwidth allocations satisfying this fulfillment
	floor.
\end{proposition}

\begin{proof}
	The first constraint in \eqref{eq:qos_bandwidth_alloc}, together with the
	monotonicity of $\rho_i(b_i)$, ensures
	$\rho_i(b_i)\ge\rho^{\rm floor}=\beta\rho^{\rm mm}$ for every request.
	After allocating the bandwidth required by this floor, admitting request
	$i\in\mathcal U^{\rm att}$ requires the incremental bandwidth
	\[
	\Delta b_i
	=
	b_i^{\rm req}(1)
	-
	b_i^{\rm req}(\rho^{\rm floor}).
	\]
	Since all such requests have unit admission value, selecting them in
	ascending order of $\Delta b_i$ maximizes the number that can reach their
	targets within the remaining bandwidth. Moreover, $y_i=1$ is feasible
	only if $b_i\ge b_i^{\rm req}(1)$, so every admitted request satisfies its
	calibrated target requirement.
\end{proof}

TQRA relies on calibrated group-level utility--budget relations and
conservative channel bounds rather than unknown request-specific utility
relationships or exact instantaneous channel realizations.
\section{Experimental Results}\label{sec:experiments}
This section evaluates the proposed framework from three perspectives: visual-demand estimation, token-selection efficiency, and multi-user wireless resource allocation. We first describe the experimental setup, followed by the evaluation of Q-VDE and DPRG-TS, and finally assess TQRA under
heterogeneous wireless conditions.
\subsection{Experimental Setup}
	\begin{figure*}[!b]
	\centering
	\includegraphics[width=\linewidth]{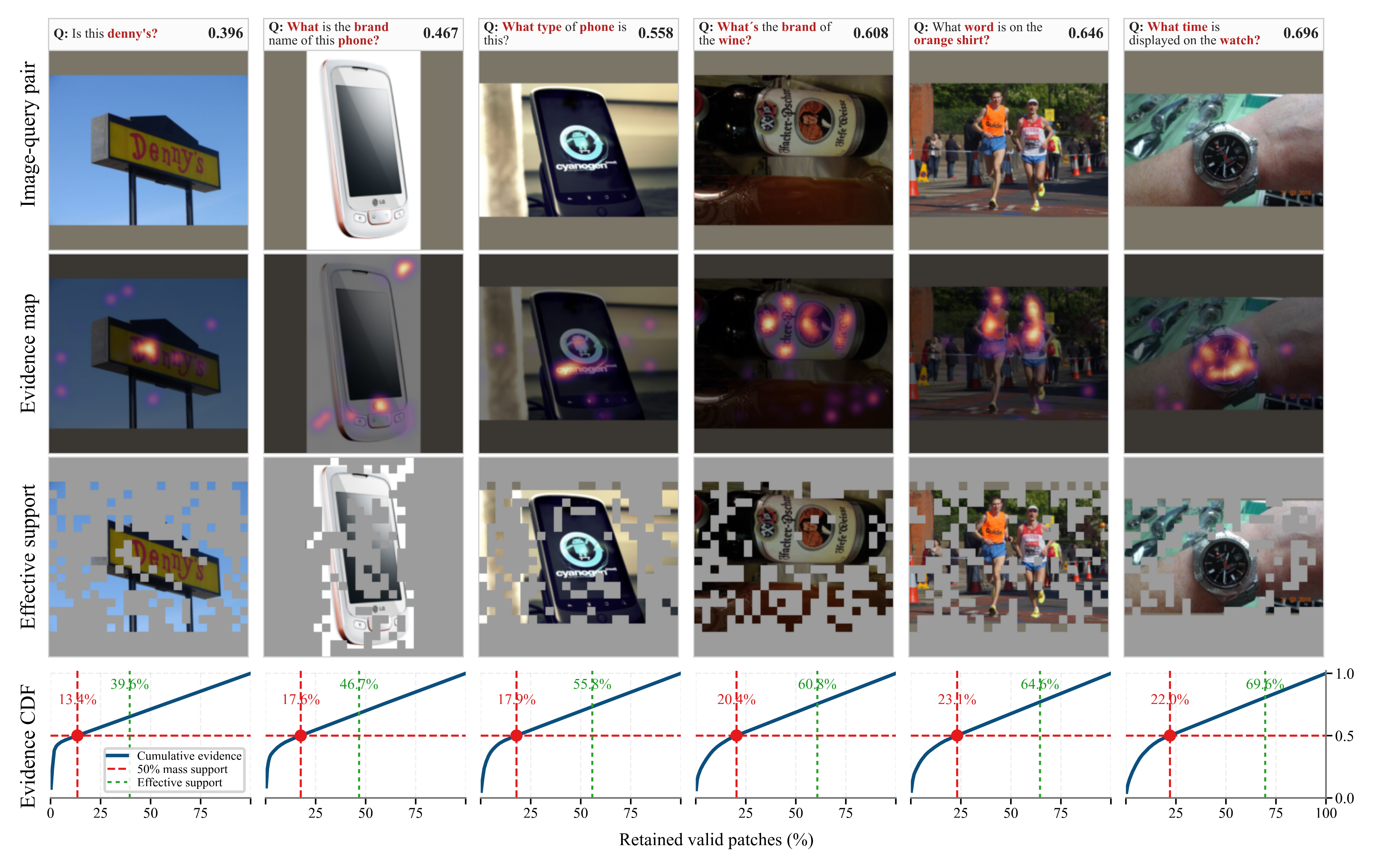}
	\caption{Qualitative interpretation of query-conditioned visual demand. Each
		column shows an image--query pair, its fused evidence map, an entropy-based
		support visualization, and the corresponding evidence CDF. Larger Q-VDE scores are associated
		with evidence distributed over a broader fraction of valid visual patches.}
	\label{fig:qvdesixintegratedtransposed}
\end{figure*}

\subsubsection{VLM Inference Setup}

We conduct the VLM experiments on all 5,000 image--question pairs in the
TextVQA validation set~\cite{singh2019textvqa} using
LLaVA-v1.5-7B~\cite{liu2024improved}. Under this model configuration, each image is
represented by 576 visual tokens. Visual features are mapped through the
frozen multimodal projector, while query-token embeddings are obtained from
the language-model embedding layer, providing the common embedding space used
by Q-VDE. The CLS-based visual prior is obtained by averaging the last-layer
CLS-to-patch attention over attention heads.
Decoding is deterministic with temperature zero, and performance is measured
using the standard TextVQA soft accuracy. Unless otherwise stated, Q-VDE uses
the cumulative-mass threshold $\eta=0.70$. All token-selection methods use the
same VLM, prompts, token budgets, and decoding settings.

\subsubsection{Wireless System Setup}

Each wireless realization contains 24 concurrent requests. The estimated SNR
$\widehat\gamma_i^{\rm dB}$ is uniformly distributed over $[3,18]$~dB,
with zero-mean Gaussian estimation error having a standard deviation of
2~dB. Resource allocation uses a conservative lower SNR estimate, converted
to the linear scale for rate calculation. The available transmission time
$T_i^{\rm tx}$ is uniformly distributed over $[80,120]$~ms.
We set the visual-token payload to $L_{\rm tok}=65{,}536$ bits per token, corresponding to the projected visual representation used by the adopted VLM.
	
	 \vspace{-10pt}
\subsection{Visual Demand Estimation}
\subsubsection{Query-Conditioned Evidence Dispersion}
We first examine whether the Q-VDE score provides an intuitive characterization
of how query-relevant visual evidence is distributed across visual tokens. To this end, Fig.~\ref{fig:qvdesixintegratedtransposed} shows six representative image--query pairs arranged in ascending order of $d_i$. For each example, we visualize the fused evidence distribution $\mathbf e_i$ and its cumulative distribution. For illustration, we also highlight the
$\operatorname{round}(\exp(H_i))$ tokens with the largest evidence mass,
corresponding to the effective token count defined in Section~IV-C. These highlighted tokens are used only to visualize evidence dispersion and are not the subsets selected by DPRG-TS.
Across the six examples, $d_i$ increases from 0.396 to 0.696. Lower-score examples exhibit evidence concentrated on a smaller portion of the image, whereas higher-score examples exhibit evidence distributed over a broader set of visual regions. The corresponding evidence CDFs show the same change in 	mass concentration. This behavior follows directly from the entropy-based construction of Q-VDE: concentrated evidence produces lower entropy and hence a smaller effective token count, while more dispersed evidence produces higher
entropy and a larger normalized demand score.

\subsubsection{Validation of the Demand Groups}
\begin{figure*}[tb]
 	\centering
 	\begin{minipage}[b]{0.32\linewidth}
 		\centering
 		\includegraphics[width=\linewidth]{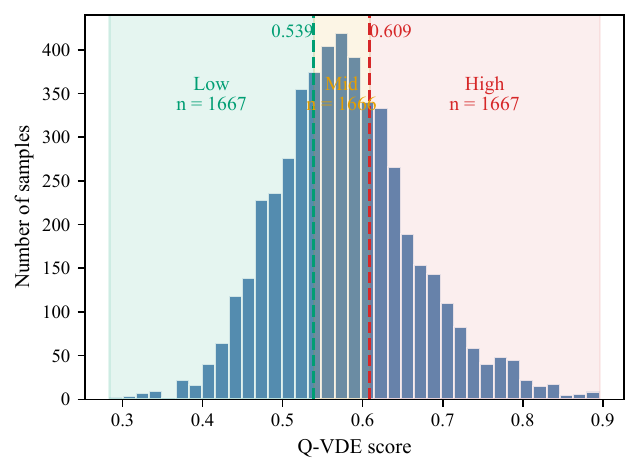}\\[-1mm]
 		\footnotesize (a) Score distribution.
 	\end{minipage}
 	\hfill
 	\begin{minipage}[b]{0.32\linewidth}
 		\centering
 		\includegraphics[width=\linewidth]{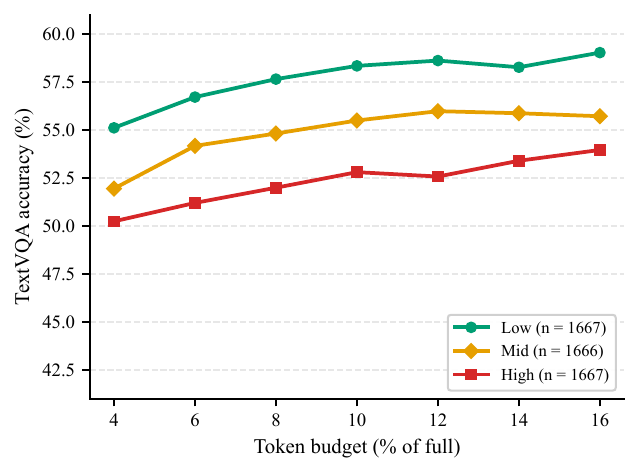}\\[-1mm]
 		\footnotesize (b) CLS-guided selection.
 	\end{minipage}
 	\hfill
 	\begin{minipage}[b]{0.32\linewidth}
 		\centering
 		\includegraphics[width=\linewidth]{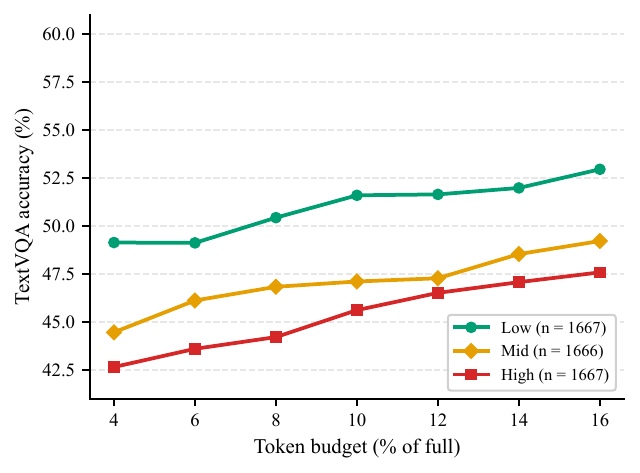}\\[-1mm]
 		\footnotesize (c) Spatial-uniform selection.
 	\end{minipage}
 	\caption{Quantitative validation of Q-VDE stratification on TextVQA.
 		(a) Score distribution and fixed tertile thresholds. (b)--(c) Accuracy--budget
 		curves for the resulting demand groups under two different selectors.}
 	\label{fig:qvdequantilegroupsaccuracydistribution}
 \end{figure*}

We examine whether the demand differences identified by Q-VDE persist under different token-selection strategies. The 5,000 samples are partitioned at the 33rd and 67th percentiles of $d_i$, corresponding to thresholds $t_1=0.539$ and $t_2=0.609$. The resulting low-, medium-, and high-demand groups are evaluated over retention ratios from 4\% to 16\% using CLS-Guided and Spatial-Uniform selection.
As shown in Fig.~\ref{fig:qvdequantilegroupsaccuracydistribution}, the three groups consistently follow the ordering
$\text{Low}>\text{Mid}>\text{High}$ across all evaluated retention ratios under both selectors. The low--high accuracy gap remains around 5~pp across the tested budgets.
 This consistent separation indicates that a larger Q-VDE score is associated with greater sensitivity to token compression. This is consistent with the Q-VDE construction, since more dispersed query-relevant evidence is less likely to be preserved under a small token budget.
 \vspace{-10pt}
\subsection{Token Selection Efficiency}
\subsubsection{Overall Accuracy--Budget Performance}
We first evaluate whether DPRG-TS preserves VLM accuracy more effectively
under a fixed visual-token budget and examine the contributions of its
relevance and diversity components. DPRG-TS uses $\lambda=0.9$ in this
comparison and is evaluated over retention ratios from 2\% to 40\%.
We compare it with four controlled alternatives: EA-Relevance-Guided
($\lambda=1$), which removes the diversity term; CLS-Guided, which removes
query-conditioned evidence; Q-VDE Support-Uniform, which removes relevance
ranking within the retained domain; and Spatial-Uniform, which removes
semantic guidance.
As shown in Table~\ref{tab:token_selection_main}, DPRG-TS consistently
achieves the highest accuracy across the evaluated budgets. The advantage is
most pronounced under strong compression: at 6\% retention, DPRG-TS exceeds
Q-VDE Support-Uniform and Spatial-Uniform by 6.15 and 8.43~pp, respectively.
Compared with relevance-only selection, incorporating diversity provides an
additional gain of up to 0.70~pp.
These results indicate that relevance-guided token prioritization provides the
main performance advantage under limited budgets, while diversity further
improves the retained representation by reducing redundant selections.

			\begin{table*}[t]
				\centering
				\caption{Token-selection accuracy on TextVQA under different token budgets. Bold and underlined values denote the best and second-best results, respectively.}
				\label{tab:token_selection_main}
				\vspace{-1mm}
				
				\small
				\renewcommand{\arraystretch}{1.08}
				\setlength{\tabcolsep}{3pt}
				
				\begin{tabular*}{\textwidth}{
						@{\extracolsep{\fill}} l *{6}{c} @{}
					}
					\toprule
					Method & \textbf{2\%} & \textbf{4\%} & \textbf{6\%}
					& \textbf{8\%} & \textbf{10\%} & \textbf{12\%} \\
					\midrule
					DPRG-TS (Ours)
					& \textbf{50.59} & \textbf{52.96} & \textbf{54.72}
					& \textbf{55.55} & \textbf{56.19} & \textbf{56.51} \\
					EA-Relevance-Guided
					& \underline{50.47} & \underline{52.57} & \underline{54.05}
					& \underline{55.19} & \underline{55.67} & \underline{56.03} \\
					CLS-Guided
					& 49.66 & 52.44 & 54.04 & 54.83 & 55.56 & 55.73 \\
					Q-VDE Support-Uniform
					& 45.06 & 47.68 & 48.57 & 49.84 & 50.46 & 51.65 \\
					Spatial-Uniform
					& 43.42 & 45.43 & 46.29 & 47.17 & 48.12 & 48.49 \\
					
					\midrule
					Method & \textbf{14\%} & \textbf{16\%} & \textbf{18\%}
					& \textbf{20\%} & \textbf{28\%} & \textbf{40\%} \\
					\midrule
					DPRG-TS (Ours)
					& \textbf{56.72} & \textbf{56.85} & \textbf{57.27}
					& \textbf{57.32} & \textbf{57.61} & \textbf{57.96} \\
					EA-Relevance-Guided
					& \underline{56.25} & \underline{56.43} & \underline{56.57}
					& \underline{56.77} & \underline{57.39} & \underline{57.63} \\
					CLS-Guided
					& 55.86 & 56.25 & 56.53 & 56.67 & 57.24 & 57.61 \\
					Q-VDE Support-Uniform
					& 52.37 & 52.78 & 53.26 & 53.83 & 55.72 & 56.89 \\
					Spatial-Uniform
					& 49.21 & 49.93 & 50.35 & 50.54 & 51.75 & 54.62 \\
					\bottomrule
				\end{tabular*}
				
				\vspace{-1mm}
			\end{table*}

\subsubsection{Communication Savings at Target Accuracy}

\begin{figure}
			\centering
			\includegraphics[width=1\linewidth]{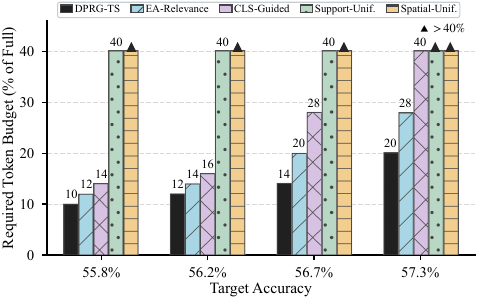}
			\caption{Minimum evaluated visual-token budget required to reach selected
				TextVQA accuracy targets. Lower bars indicate greater communication
				efficiency; upward markers denote targets not attained by 40\%.}
			\label{fig:minimumtokenbudgetfortargetaccuracy}
		\end{figure}

We next examine whether the accuracy gains of DPRG-TS translate into lower
visual-token transmission requirements at a fixed target accuracy. We invert
the measured accuracy--budget curves and report, without interpolation, the
minimum evaluated retention ratio that reaches each target.
As shown in Fig.~\ref{fig:minimumtokenbudgetfortargetaccuracy}, DPRG-TS
consistently requires fewer visual tokens to reach the evaluated targets.
For example, at the most stringent target of 57.3\%, DPRG-TS requires 20\%
retention, compared with 28\% for EA-Relevance-Guided and 40\% for
CLS-Guided, corresponding to token-count reductions of 28.6\% and 50.0\%,
respectively. 
These results show that modest accuracy improvements can translate into
substantial communication savings, as DPRG-TS reaches the same target
accuracy with a considerably smaller visual-token budget.

\subsubsection{Impact of the Relevance--Diversity Weight}

\begin{figure*}[t]
			\centering
			\includegraphics[width=1\linewidth]{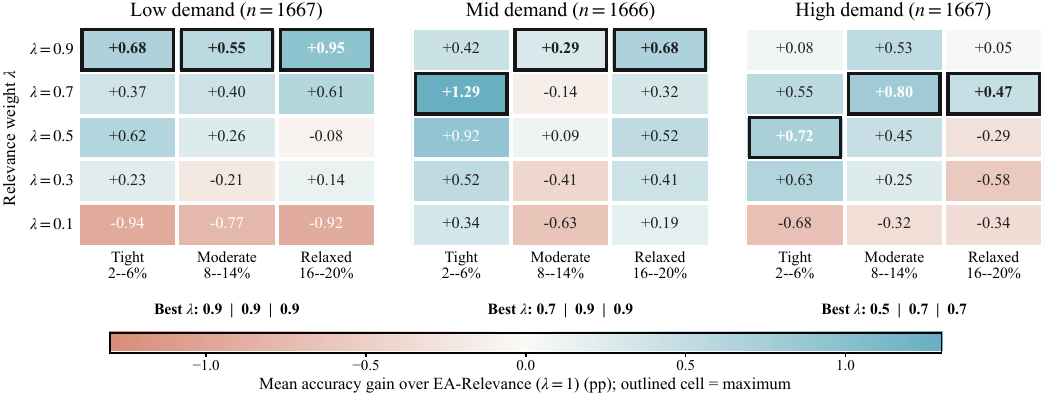}
			\caption{Sensitivity of DPRG-TS to the relevance--diversity weight. Values
				are mean TextVQA accuracy gains (pp) over relevance-only selection
				($\lambda=1$); outlined cells identify the largest gain in each
				demand--budget regime. Each cell reports an offline evaluation for a
				fixed demand--budget regime.}
			\label{fig:dprg_lambda_sensitivity}
		\end{figure*}

We examine the sensitivity of DPRG-TS to the relevance--diversity weight
$\lambda$ by evaluating
$\lambda\in\{0.1,0.3,0.5,0.7,0.9,1.0\}$, where $\lambda=1$ corresponds
to relevance-only selection. For analysis, the evaluated retention ratios are
grouped into tight (2--6\%), moderate (8--14\%), and relaxed (16--20\%)
regimes, and Fig.~\ref{fig:dprg_lambda_sensitivity} reports the mean accuracy
gain over $\lambda=1$ in each regime.
The preferred relevance--diversity balance varies with visual demand.
Low-demand requests consistently favor $\lambda=0.9$, whereas higher-demand
requests generally benefit from smaller $\lambda$, with the largest observed
gain reaching 1.29~pp. In contrast, excessively small $\lambda$ can degrade
accuracy, indicating that diversity should complement rather than dominate
query relevance.
These results suggest that broader visual demand can benefit from a stronger
redundancy penalty, while sufficient relevance weighting remains necessary to
preserve task-relevant evidence.

\subsubsection{Qualitative Patch Redistribution}

\begin{figure*}
			\centering
			\includegraphics[width=1\linewidth]{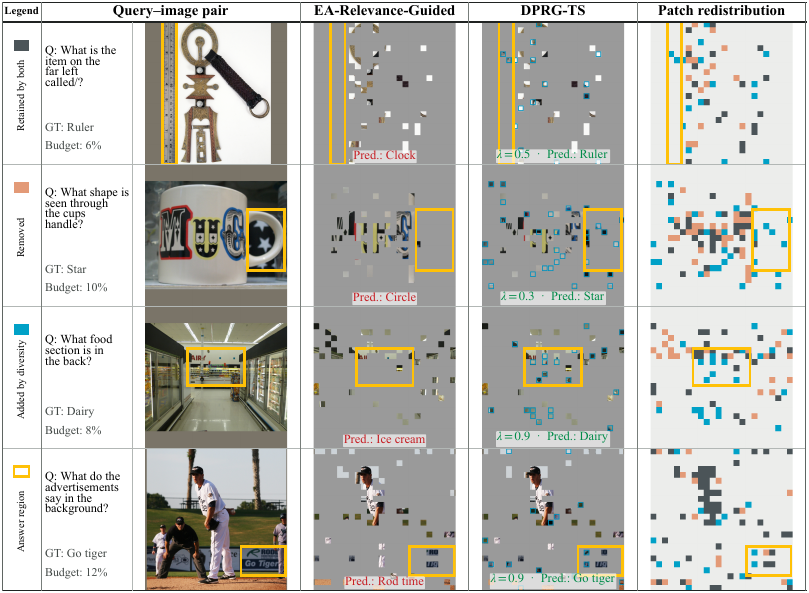}
			\caption{Representative patch redistribution from EA-Relevance-Guided to
				DPRG-TS. Dark patches are retained by both methods, orange patches are removed,
				cyan patches are added by diversity, and yellow boxes indicate answer-related
				regions. Predictions are reported beneath the corresponding selections.}
			\label{fig:dprgdiversitybenefitexamples}
		\end{figure*}

We next illustrate how diversity-aware selection changes the transmitted
visual evidence under the same token budget. Figure~\ref{fig:dprgdiversitybenefitexamples}
shows four representative cases in which DPRG-TS answers correctly whereas
EA-Relevance-Guided fails.
In these examples, relevance-only selection repeatedly allocates tokens to
visually similar high-score regions, while DPRG-TS redistributes part of the
budget to complementary regions and thereby preserves a more complete set of task-relevant evidence. 
These examples illustrate the qualitative benefit of diversity, while the average performance gain is quantified in
Table~\ref{tab:token_selection_main}.

\subsection{QoS-Aware Wireless Allocation}
For the wireless evaluation, a request is considered target-satisfied when its delivered token budget meets the calibrated group-level accuracy target.
Accordingly, the satisfaction ratio measures whether the allocated resources meet the calibrated requirement, rather than whether each individual sample is answered correctly.
	\begin{figure*}[t]
		\centering
		\begin{minipage}[t]{0.48\linewidth}
			\centering
			\includegraphics[width=\linewidth]{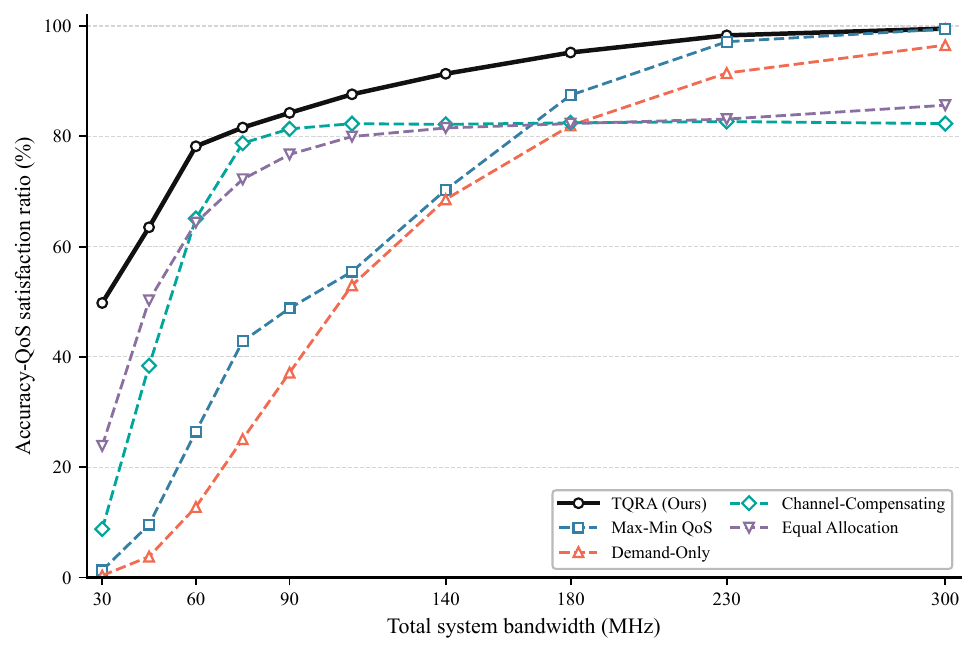}
			\vspace{-1mm}
			\footnotesize (a) Accuracy-QoS satisfaction versus system bandwidth.
		\end{minipage}
		\hfill
		\begin{minipage}[t]{0.48\linewidth}
			\centering
			\includegraphics[width=\linewidth]{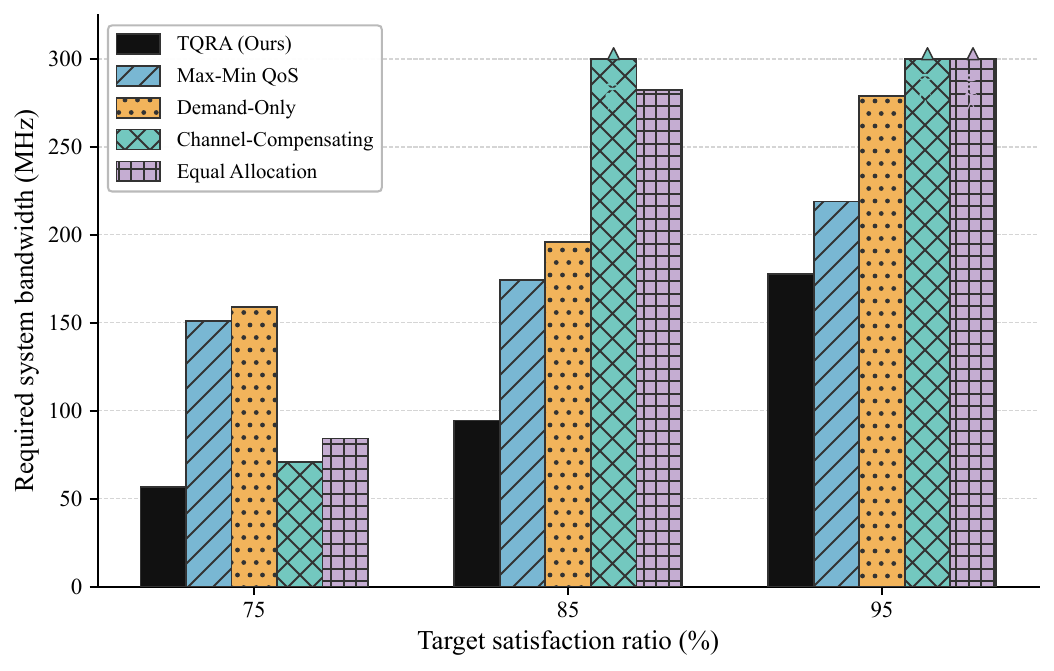}
			\vspace{-1mm}
			\footnotesize (b) Bandwidth required for a target-accuracy satisfaction ratio.
		\end{minipage}
		\caption{System-level Accuracy-QoS performance under request-dependent token
			requirements and heterogeneous wireless conditions.}
		\label{fig:wireless_qos_main}
	\end{figure*}
	
	\begin{figure}[t]
		\centering
		\includegraphics[width=\linewidth]{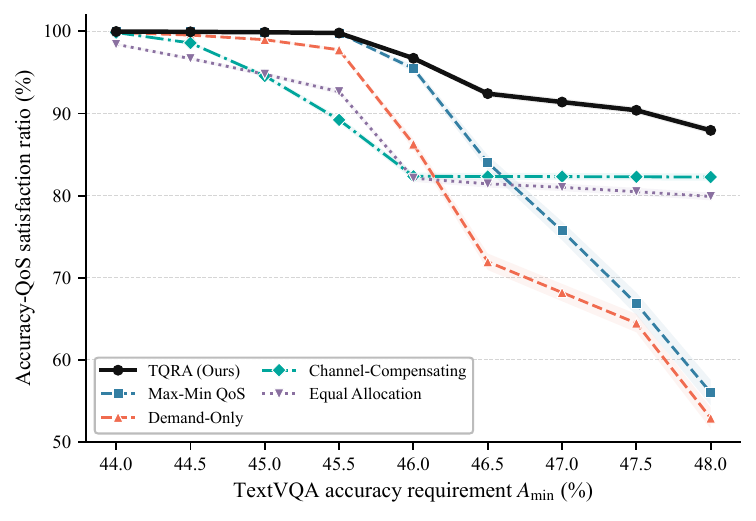}
		\caption{Robustness to increasing TextVQA accuracy requirements.}
		\label{fig:wireless_qos_robustness}
		\vspace{-10pt}
	\end{figure}
		
\subsubsection{Bandwidth--Satisfaction Tradeoff}

We evaluate whether TQRA can improve target satisfaction by jointly accounting
for request-dependent visual demand and wireless transmission cost. We compare
TQRA with Max-Min QoS, Demand-Only, Channel-Compensating, and Equal Allocation
under a 48\% TextVQA accuracy target, while varying the total system bandwidth
from 30 to 300~MHz. For TQRA, $\beta$ is selected offline from
$\{0,0.05,\ldots,1\}$ using 500 calibration scheduling realizations and then
fixed for evaluation on 1,200 disjoint realizations. All policies are evaluated
under the same request and channel realizations.
As shown in Fig.~\ref{fig:wireless_qos_main}(a), TQRA achieves the highest
target-satisfaction ratio in the bandwidth-limited and intermediate regimes.
At 60~MHz, it satisfies approximately 78\% of requests, compared with about
65\% for the strongest evaluated baseline, a gain of approximately
13 percentage points.
The same advantage translates into lower bandwidth requirements. As shown in Fig.~\ref{fig:wireless_qos_main}(b), achieving 85\% target satisfaction
requires approximately 95~MHz with TQRA, compared with about 175~MHz for the
lowest-bandwidth competing policy, corresponding to a reduction of
approximately 46\%. The gain is largest in this intermediate operating regime,
where bandwidth is sufficient to satisfy part of the requests and
jointly considering their token requirements and transmission costs enables
resources to be directed toward requests that can reach their targets more efficiently.
		
\subsubsection{Robustness to the Task-Accuracy Requirement}

We evaluate the robustness of TQRA to increasingly stringent inference
requirements by fixing the total system bandwidth at 110~MHz and
$\beta=0.4$, while varying the TextVQA accuracy target from 44\% to 48\%.
As shown in Fig.~\ref{fig:wireless_qos_robustness}, TQRA maintains high
target satisfaction as the accuracy requirement increases. At the most
stringent 48\% target, it achieves 87.94\% satisfaction, outperforming the
strongest evaluated baseline by 5.69 percentage points.
The advantage becomes more pronounced at higher accuracy requirements because
the corresponding token requirements increase and fewer requests can be
simultaneously supported. In this regime, jointly accounting for
request-dependent token demand and transmission cost enables TQRA to use the
limited bandwidth more effectively.

\raggedbottom
\section{Conclusion}\label{sec:conclusion}
This work demonstrated the value of request-level visual demand as a
cross-layer signal for wireless-edge VLM inference. By linking
query-conditioned visual evidence with token requirements and communication
costs, the proposed framework enabled bandwidth allocation to reflect the
inference needs of individual requests. The results showed that this
demand-aware coordination improved both visual-token efficiency and calibrated
target satisfaction under limited wireless resources.
	\bibliographystyle{IEEEtran}
	\bibliography{yann}
		
	\end{document}